\documentclass[runningheads]{llncs}
\ifdefined\pdfminorversion\pdfminorversion=7\relax\fi
\usepackage[T1]{fontenc}

\usepackage{graphicx,verbatim}
\usepackage{amsmath,amssymb}
\usepackage{booktabs}
\usepackage{tabularx}

\usepackage{multirow}
\usepackage{siunitx}
\usepackage{xurl}
\usepackage[hidelinks]{hyperref}

\usepackage{marvosym}

\begin{document}

\title{Radiology–Pathology Fusion for Multi-Task Glioma Characterization}

\author{
Bokai Zhao$^\text{1,2}$,
Yiyang Zhang$^\text{2}$,
Zihao Yin$^\text{1,2}$,
Ming Song$^\text{1,2}$, \\
Zhenyu Zhang$^\text{3,}$\textsuperscript{\Letter}
and Tianzi Jiang$^\text{1,2,}$\textsuperscript{\Letter}
}
\authorrunning{Zhao et al.}
\institute{
$^\text{1}$School of Artificial Intelligence, University of Chinese Academy of Sciences. \\
$^\text{2}$Brainnetome Center, Institute of Automation, Chinese Academy of Sciences. \\
$^\text{3}$Department of Neurosurgery, The First Affiliated Hospital of Zhengzhou University. \\
}

\maketitle

\begin{abstract}
Magnetic resonance imaging (MRI) and histopathology capture different features of gliomas. We investigated whether combining them improves prediction of molecular status and survival. We developed RPG to predict isocitrate dehydrogenase (IDH) mutation status, 1p/19q codeletion in patients with an IDH mutation, and overall survival (OS). A cross-scale adapter combines patch morphology with surrounding tissue structure. Each endpoint has a learned query that pools features from whole-slide images and four MRI sequences. We evaluated RPG in 1,848 patients using five-fold cross-validation with two random seeds in one development cohort and testing in three held-out cohorts. RPG had the highest mean score among four fusion methods for each endpoint in all four cohorts. In the External-1 cohort, the mean area under the precision--recall curve (PR-AUC) was 0.8587 for IDH and 0.7858 for 1p/19q. Harrell's C-index for OS averaged 0.6731. With paired inputs, joint training yielded higher mean scores than single-task training for all three endpoints in every cohort. Under joint training, the bimodal model achieved higher mean IDH PR-AUC than either unimodal model in all four cohorts.
\end{abstract}

\section{Introduction}
\label{sec:introduction}

After biopsy or resection of a diffuse glioma in an adult, clinicians must establish the tumor type and discuss the likely course of the disease with the patient.
In the WHO classification of adult-type diffuse gliomas, isocitrate dehydrogenase (IDH) status separates IDH-wildtype glioblastoma from IDH-mutant astrocytoma and oligodendroglioma~\cite{louis2021who}.
Among IDH-mutant tumors, whole-arm 1p/19q codeletion distinguishes oligodendroglioma from astrocytoma~\cite{louis2021who,sahm2023molecular}. For CNS WHO grade~3 tumors, this distinction informs the choice of chemotherapy~\cite{blakeley2025guideline}.
Molecular subtype is also associated with overall survival (OS), although outcomes still vary within each subtype~\cite{tcga2015lowergrade,darvishi2020prognostic}.
Access to specialized molecular assays varies across centers~\cite{sahm2023molecular}.
We therefore asked what routinely acquired preoperative magnetic resonance imaging (MRI) and hematoxylin and eosin (H\&E) slides can tell us about both molecular status and survival.

MRI depicts the extent of the tumor, whereas histology reveals the architecture and cellular morphology of the sampled tissue.
For example, among patients with grade~2 or~3 IDH-mutant, 1p/19q-codeleted gliomas, larger tumor diameter on preoperative MRI was associated with shorter OS~\cite{darvishi2020prognostic}.
On H\&E whole-slide images (WSIs), low-magnification tissue architecture provides context for the cellular morphology visible at high magnification~\cite{chen2022hipt}, and WSI-based models have predicted both IDH mutation and 1p/19q codeletion~\cite{hewitt2023subtype}.
The relative contribution of MRI may differ even between the two molecular endpoints. In the MM-MoE subtyping model, attribution analysis assigned greater importance to MRI features for IDH status than for 1p/19q status~\cite{saueressig2026glioma}.
This finding raises a question for joint prediction. Should each endpoint draw on different regions of the MRI volume and the slide?

Prior multi-task imaging models have jointly predicted tumor biology and survival from gastric CT and glioma MRI~\cite{jiang2023biology,wu2024multitask}.
In paired MRI and histopathology, aligning features across modalities and pooling them across regions are distinct design choices. Even when a model aligns the two modalities, it may still use the same spatial weights for every endpoint.
CTF and SeekFlow focus on cross-modal alignment through clinical concepts and learned prototypes, respectively~\cite{chen2026ctf,huang2026seekflow}.
SMuRF pools CT and histology features into a shared representation before predicting grade and disease-free survival in oropharyngeal cancer~\cite{song2025multimodal}. Its prediction heads therefore cannot reweight the original regions separately.
Pooling patches separately for each endpoint also makes the tissue context of each patch important.
TITAN derives tissue context from high-magnification patches and their spatial arrangement~\cite{TITAN}. Its standard slide encoder has no separate input for a low-magnification view of the same tissue.
We address these two design choices by learning a separate spatial weighting for each endpoint and incorporating low-magnification context into the patch features before pooling.

We introduce \emph{Radiology--Pathology Fusion for Multi-Task Glioma Characterization} (RPG) to jointly predict IDH mutation status, 1p/19q codeletion in IDH-mutant tumors, and OS from paired multi-sequence MRI and H\&E slides.
RPG builds on frozen 3DINO and TITAN encoders for MRI and pathology, respectively~\cite{3DINO,TITAN}.
Our contributions are as follows.
\begin{itemize}
    \item \textbf{Endpoint-specific radiology--pathology fusion.} Learned queries weight MRI regions and pathology patches separately for each endpoint. The fusion module combines the two readouts into an endpoint-specific patient representation.
    \item \textbf{Cross-scale pathology adaptation.} The Slide Adapter first aggregates features from nearby $20\times$ patches into a $1.25\times$ view of the same tissue region. It then passes the updated tissue context back to the patch features used by each query.
    \item \textbf{Evaluation across four glioma cohorts.} We compared RPG with three fusion methods in 1,848 patients from one development cohort, a held-out cohort from the same institution, and two external cohorts. We compared joint and single-task training with the same inputs, then examined how pairing MRI with histopathology affected each endpoint under joint training. Across all four cohorts, the bimodal model achieved higher mean IDH PR-AUC than either jointly trained unimodal model.
\end{itemize}

\section{Methods}
\subsection{Problem Formulation and Overview}

RPG takes an H\&E-stained whole-slide image and four MRI sequences from the same patient as input. The sequences are T1-weighted (T1), contrast-enhanced T1-weighted (T1c), T2-weighted (T2), and FLAIR.
The two molecular tasks are to predict IDH mutation status and, among patients with a confirmed IDH mutation, 1p/19q codeletion status.
We train both classifiers jointly with a discrete-time model of overall survival (OS) that accounts for right censoring.

\begin{figure}[t]
    \centering
    \includegraphics[width=\linewidth]{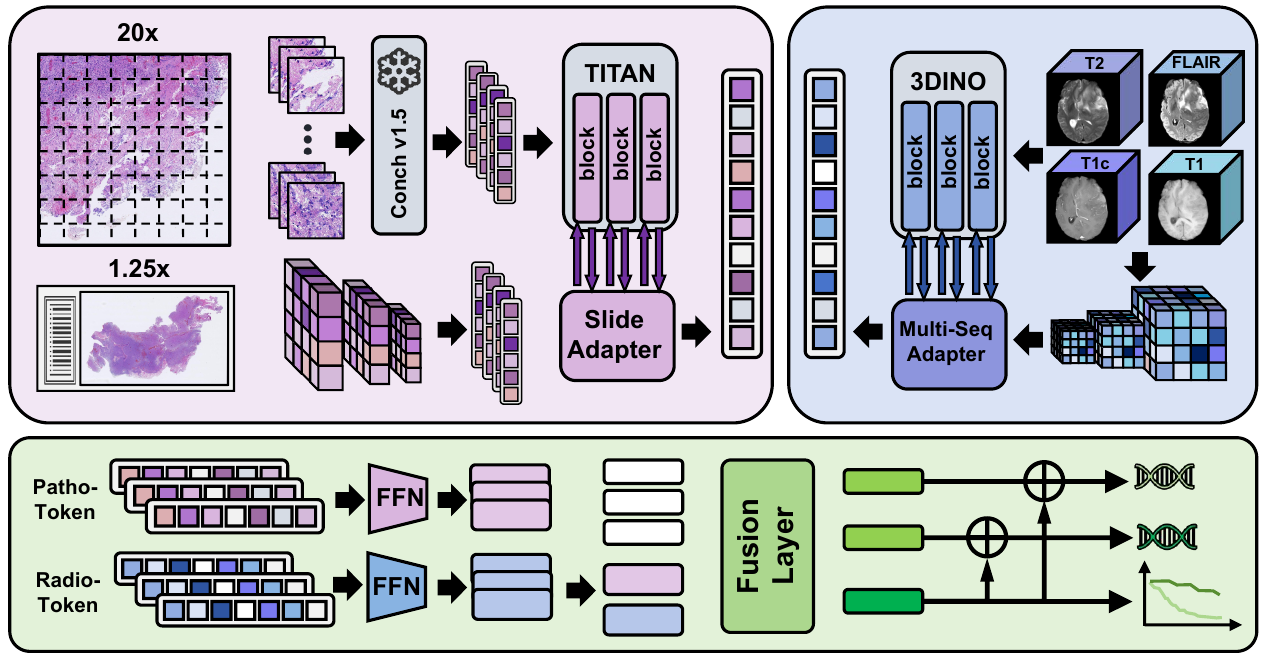}
    \caption{Overview of RPG. The pathology branch (top left) combines $20\times$ patch features with $1.25\times$ tissue context. The MRI branch (top right) integrates four sequences. Each task query (bottom) reads from both branches. The circled plus signs denote concatenation of the OS representation with each molecular representation, as in Eq.~(\ref{eq:mol-concat}).}
    \label{fig:rpg-overview}
\end{figure}

The two branches preserve spatial information in their own coordinate systems (Fig.~\ref{fig:rpg-overview}). The pathology branch uses a low-magnification view of the tissue to refine local patch features. The MRI branch integrates the four sequences while preserving their three-dimensional layout.
For each endpoint, the fusion module attends separately to both token sets and combines the two readouts for prediction.

\subsection{Cross-Scale Adaptation of the Pathology Foundation Model}

CONCH v1.5 encodes H\&E patches at $20\times$ magnification~\cite{CONCH}. A frozen six-layer TITAN transformer processes the patch features using an ALiBi positional bias to encode spatial relationships across the slide~\cite{TITAN}.

\noindent\textbf{Slide Adapter.}
High-magnification patches capture local morphology but show little of the surrounding tissue. We insert a trainable Slide Adapter after the second and fourth TITAN layers. A shared convolutional neural network extracts features from $1.25\times$ views of the same tissue. We project these features and the corresponding $20\times$ patch features into a common embedding space.

\noindent\textbf{Cross-Scale Attention.}
Within each region $r$, low-magnification features first attend to nearby high-magnification patches. The patches then attend to the updated low-magnification features to incorporate tissue context. The two updates are
\begin{equation}
\begin{aligned}
\widetilde{\mathbf{L}}_r
&=
\operatorname{CA}
(\mathbf{L}_r,\mathbf{H}_r,\mathbf{H}_r;
\mathbf{M}_r^{L\leftarrow H}),\\
\widetilde{\mathbf{H}}_r
&=
\operatorname{CA}
(\mathbf{H}_r,\widetilde{\mathbf{L}}_r,
\widetilde{\mathbf{L}}_r;
\mathbf{M}_r^{H\leftarrow L}),
\end{aligned}
\end{equation}
where $\mathbf{L}_r$ and $\mathbf{H}_r$ denote low- and high-magnification features. In each direction, $\operatorname{CA}(Q,K,V;M)$ applies four-head cross-attention with a mask $M$ that restricts attention to the local spatial neighborhood.

\noindent\textbf{Feature Integration.}
We project the updated patch features back to their original dimension and average features at overlapping positions when reassembling the slide. The updated low-magnification features pass to the next adapter. After the second adaptation stage, we normalize the TITAN output, remove the CLS token, and project the remaining tokens into the shared space as follows.
\begin{equation}
\mathbf{P}
=
\mathbf{F}_p^{\mathrm{out}}\mathbf{W}_p
\in\mathbb{R}^{N\times256},
\end{equation}
where $\mathbf{F}_p^{\mathrm{out}}\in\mathbb{R}^{N\times d_p}$ contains the $N$ pathology tokens and $\mathbf{W}_p\in\mathbb{R}^{d_p\times256}$ projects each token into the shared space.

\subsection{Multi-Sequence Adaptation of the MRI Foundation Model}

\noindent\textbf{Multi-Sequence Adapter.}
We adapt the 3D ViT-Adapter from 3DINO~\cite{3DINO} to process four MRI sequences. A shared, frozen 3DINO-ViT encodes each sequence separately. In parallel, a trainable spatial-prior branch processes all four channels together. The branches exchange information through four stages of deformable attention. Each exchange uses the mean of the ViT features across sequences and preserves the individual feature streams for subsequent processing.

\noindent\textbf{Feature Aggregation.}
At the coarsest scale, we concatenate the four ViT feature maps along the channel dimension, apply a $1\times1\times1$ convolution, and add the spatial-prior features at the same resolution. We normalize the result, flatten the spatial grid into 343 tokens, and project each token to 256 dimensions to obtain
\begin{equation}
\mathbf{R}
\in\mathbb{R}^{343\times256},
\end{equation}
where $\mathbf{R}$ is the sequence of MRI tokens.

\subsection{Radiology--Pathology Fusion for Multi-Task Prediction}

\noindent\textbf{Task-Specific Queries.}
We stack one learnable query per endpoint to form the initial query matrix
\begin{equation}
\mathbf{Q}^{(0)}
=
\begin{bmatrix}
\mathbf{q}_{\mathrm{IDH}}^{(0)}\\
\mathbf{q}_{\mathrm{1p/19q}}^{(0)}\\
\mathbf{q}_{\mathrm{OS}}^{(0)}
\end{bmatrix}
\in\mathbb{R}^{3\times256}.
\end{equation}
In each of two blocks ($l=0,1$), the queries attend to the pathology and MRI tokens in parallel. All three queries share the parameters of each block. The updates are
\begin{equation}
\begin{aligned}
\mathbf{A}_p^{(l)}
&=
\operatorname{CA}
(\operatorname{LN}(\mathbf{Q}^{(l)}),
\mathbf{P},\mathbf{P}),\\
\mathbf{A}_r^{(l)}
&=
\operatorname{CA}
(\operatorname{LN}(\mathbf{Q}^{(l)}),
\mathbf{R},\mathbf{R}),\\
\widetilde{\mathbf{Q}}^{(l)}
&=
\mathbf{Q}^{(l)}
+
[\mathbf{A}_p^{(l)}\Vert\mathbf{A}_r^{(l)}]\mathbf{W}_f,\\
\mathbf{Q}^{(l+1)}
&=
\widetilde{\mathbf{Q}}^{(l)}
+
\operatorname{FFN}
(\widetilde{\mathbf{Q}}^{(l)}),
\end{aligned}
\end{equation}
where $\operatorname{LN}$ denotes layer normalization and $\operatorname{CA}$ denotes four-head cross-attention. We concatenate the two readouts along the feature dimension ($\Vert$) and project them back to 256 dimensions using $\mathbf{W}_f\in\mathbb{R}^{512\times256}$. Each query then passes through a position-wise feed-forward network ($\operatorname{FFN}$) with a residual connection. After the second block, layer normalization yields
\begin{equation}
\mathbf{Z}_q
=
\operatorname{LN}(\mathbf{Q}^{(2)})
\in\mathbb{R}^{3\times256},
\end{equation}
whose rows correspond to $\mathbf{z}_{\mathrm{IDH}}$, $\mathbf{z}_{\mathrm{1p/19q}}$, and $\mathbf{z}_{\mathrm{OS}}$, respectively.

\noindent\textbf{Molecular Supervision of the OS Representation.}
We concatenate the OS representation with each molecular representation to form the inputs to the two classifiers,
\begin{equation}\label{eq:mol-concat}
\begin{aligned}
\mathbf{h}_{\mathrm{IDH}}
&=
[\mathbf{z}_{\mathrm{IDH}}\Vert\mathbf{z}_{\mathrm{OS}}],\\
\mathbf{h}_{\mathrm{1p/19q}}
&=
[\mathbf{z}_{\mathrm{1p/19q}}\Vert\mathbf{z}_{\mathrm{OS}}],
\end{aligned}
\end{equation}
so both classification losses also update the OS representation during training.

\noindent\textbf{Prediction and Optimization.}
Each molecular classifier is a multilayer perceptron with two layers. The survival head uses only the OS representation. The three outputs are
\begin{equation}
\begin{aligned}
\mathbf{o}_{\mathrm{IDH}}
&=
f_{\mathrm{IDH}}(\mathbf{h}_{\mathrm{IDH}}),\\
\mathbf{o}_{\mathrm{1p/19q}}
&=
f_{\mathrm{1p/19q}}(\mathbf{h}_{\mathrm{1p/19q}}),\\
\mathbf{o}_{\mathrm{OS}}
&=
f_{\mathrm{OS}}(\mathbf{z}_{\mathrm{OS}}),
\end{aligned}
\end{equation}
where the molecular classifiers return two-class logits and $f_{\mathrm{OS}}$ returns one hazard logit for each of four time intervals. We minimize the sum of the three losses,
\begin{equation}
\mathcal{L}_{\mathrm{total}}
=
\mathcal{L}_{\mathrm{IDH}}
+
\mathcal{L}_{\mathrm{1p/19q}}
+
\mathcal{L}_{\mathrm{OS}}.
\end{equation}
The two molecular losses use softmax cross-entropy. Only patients with a confirmed IDH mutation and an available 1p/19q label contribute to $\mathcal{L}_{\mathrm{1p/19q}}$. The survival loss is the discrete-time negative log-likelihood accounting for right censoring.

\section{Experiments}
\noindent\textbf{Cohorts and labels.}
We evaluated RPG in 1,848 patients across four glioma cohorts. We used Internal-1 (1,284 patients) for downstream training and model selection. The three held-out test cohorts were Internal-2 (177 patients from the same institution), External-1 (146 patients), and The Cancer Genome Atlas (TCGA, 241 patients).

IDH status was available for 1,826 patients (1,154 wild-type and 672 mutant). Among the 672 patients with an IDH mutation, 671 had a known 1p/19q status (310 codeleted and 361 non-codeleted). We evaluated 1p/19q prediction in this subgroup. All 1,848 patients had OS follow-up, with 1,322 deaths and 526 right-censored observations.

\noindent\textbf{Training and evaluation.}
We performed five-fold cross-validation on Internal-1 with two random seeds (0 and 1). Within each fold, we selected checkpoints on a separate inner validation set and excluded the outer test fold from training and model selection. We measured molecular classification performance by the area under the precision--recall curve (PR-AUC) and OS discrimination by Harrell's C-index. For the full RPG model, we selected checkpoints using the mean of the molecular PR-AUC scores and the OS C-index on the inner validation set.

We report the mean and sample standard deviation across ten runs (five folds and two seeds). In Internal-1, each model was evaluated on its outer test fold. In each held-out cohort, we evaluated all ten models on the same patients.

\subsection{Comparison with Other Fusion Methods}

We compared RPG with SeekFlow~\cite{huang2026seekflow}, CTF~\cite{chen2026ctf}, and MM-MoE~\cite{saueressig2026glioma} on all three endpoints in each cohort.

RPG had the highest mean in all 12 comparisons (Table~\ref{tab:comparison}). In External-1, mean PR-AUC was 0.8587 for IDH and 0.7858 for 1p/19q, compared with the next highest means of 0.7273 (CTF) and 0.6578 (SeekFlow), respectively. The mean OS C-index was 0.6731 for RPG and 0.6052 for CTF.

\begin{table}[!htbp]
\centering
\caption{Comparison of four fusion methods. Each entry gives the mean $\pm$ sample standard deviation across ten runs. We report PR-AUC for IDH and 1p/19q and Harrell's C-index for OS. Bold and underlined values indicate the highest and second-highest means in each row, respectively.}
\label{tab:comparison}
\fontsize{8}{9.2}\selectfont
\setlength{\tabcolsep}{2.85pt}
\renewcommand{\arraystretch}{1.15}
\begin{tabular}{llcccc}
\toprule
\multirow{2}{*}{Cohort}
& \multirow{2}{*}{Task}
& \multicolumn{4}{c}{Method} \\
\cmidrule(lr){3-6}
& & SeekFlow & CTF & MM-MoE & RPG \\
\midrule
\multirow{3}{*}{Internal-1}
& IDH & 0.8681 $\pm$ 0.0539 & \underline{0.8945 $\pm$ 0.0391} & 0.6222 $\pm$ 0.1023 & \textbf{0.9463 $\pm$ 0.0280} \\
& 1p/19q & 0.8125 $\pm$ 0.0324 & \underline{0.8270 $\pm$ 0.0404} & 0.6582 $\pm$ 0.0976 & \textbf{0.8922 $\pm$ 0.0419} \\
& OS & 0.7088 $\pm$ 0.0137 & \underline{0.7277 $\pm$ 0.0097} & 0.6887 $\pm$ 0.0186 & \textbf{0.7496 $\pm$ 0.0060} \\
\midrule
\multirow{3}{*}{Internal-2}
& IDH & 0.7779 $\pm$ 0.0291 & \underline{0.8345 $\pm$ 0.0212} & 0.4550 $\pm$ 0.0813 & \textbf{0.9459 $\pm$ 0.0067} \\
& 1p/19q & \underline{0.7637 $\pm$ 0.0736} & 0.7613 $\pm$ 0.1324 & 0.5414 $\pm$ 0.0609 & \textbf{0.8710 $\pm$ 0.0238} \\
& OS & \underline{0.7050 $\pm$ 0.0051} & 0.6919 $\pm$ 0.0061 & 0.6678 $\pm$ 0.0222 & \textbf{0.7419 $\pm$ 0.0069} \\
\midrule
\multirow{3}{*}{External-1}
& IDH & 0.6824 $\pm$ 0.0485 & \underline{0.7273 $\pm$ 0.0207} & 0.3549 $\pm$ 0.0857 & \textbf{0.8587 $\pm$ 0.0274} \\
& 1p/19q & \underline{0.6578 $\pm$ 0.0328} & 0.6174 $\pm$ 0.0736 & 0.5826 $\pm$ 0.0671 & \textbf{0.7858 $\pm$ 0.0324} \\
& OS & 0.5829 $\pm$ 0.0080 & \underline{0.6052 $\pm$ 0.0092} & 0.5846 $\pm$ 0.0267 & \textbf{0.6731 $\pm$ 0.0102} \\
\midrule
\multirow{3}{*}{TCGA}
& IDH & 0.4929 $\pm$ 0.0610 & \underline{0.7279 $\pm$ 0.0391} & 0.5110 $\pm$ 0.0438 & \textbf{0.9240 $\pm$ 0.0126} \\
& 1p/19q & 0.5834 $\pm$ 0.0746 & \underline{0.6891 $\pm$ 0.0896} & 0.4701 $\pm$ 0.1791 & \textbf{0.8292 $\pm$ 0.0341} \\
& OS & 0.6249 $\pm$ 0.0251 & \underline{0.6665 $\pm$ 0.0131} & 0.6344 $\pm$ 0.0346 & \textbf{0.7141 $\pm$ 0.0121} \\
\bottomrule
\end{tabular}
\end{table}

\subsection{Ablation Studies}

We compared single-task and joint training for each of three input configurations (pathology alone, MRI alone, and both modalities). We then compared the three inputs under joint training (Table~\ref{tab:ablation}).

\noindent\textbf{Training strategy.}
With the input modalities held fixed, joint training yielded a higher mean in 35 of 36 comparisons. For OS prediction with pathology alone in Internal-2, the mean C-index was 0.7182 with joint training and 0.7214 with single-task training.

\noindent\textbf{Input modalities.}
The jointly trained bimodal model had the highest mean in 10 of 12 comparisons across the six configurations. For IDH, its mean PR-AUC exceeded that of the stronger jointly trained unimodal model by 0.0059 to 0.0308 across the four cohorts. Among jointly trained models, pathology alone yielded a higher mean PR-AUC than the bimodal model for 1p/19q in Internal-2 (0.8764 vs.\ 0.8710). For OS in TCGA, MRI alone yielded a higher mean C-index (0.7187 vs.\ 0.7141).

\begin{table}[!htbp]
\centering
\caption{Single-task and joint training with pathology, MRI, or both. Each entry gives the mean $\pm$ sample standard deviation across ten runs. We report PR-AUC for IDH and 1p/19q and Harrell's C-index for OS. Bold and underlined values indicate the highest and second-highest means in each row, respectively.}
\label{tab:ablation}
\footnotesize
\setlength{\tabcolsep}{2pt}
\renewcommand{\arraystretch}{1.12}
\resizebox{\textwidth}{!}{%
\begin{tabular}{ll*{6}{c}}
\toprule
\multirow{2}{*}{Cohort}
& \multirow{2}{*}{Task}
& \multicolumn{2}{c}{Pathology}
& \multicolumn{2}{c}{MRI}
& \multicolumn{2}{c}{Bimodal} \\
\cmidrule(lr){3-4}
\cmidrule(lr){5-6}
\cmidrule(lr){7-8}
& & Single-task & Joint
& Single-task & Joint
& Single-task & Joint \\
\midrule

\multirow{3}{*}{Internal-1}
& IDH
& 0.9344 $\pm$ 0.0363
& \underline{0.9404 $\pm$ 0.0303}
& 0.8760 $\pm$ 0.0362
& 0.9085 $\pm$ 0.0262
& 0.9403 $\pm$ 0.0255
& \textbf{0.9463 $\pm$ 0.0280} \\

& 1p/19q
& 0.8687 $\pm$ 0.0344
& \underline{0.8873 $\pm$ 0.0361}
& 0.6664 $\pm$ 0.0552
& 0.7668 $\pm$ 0.0607
& 0.8719 $\pm$ 0.0428
& \textbf{0.8922 $\pm$ 0.0419} \\

& OS
& 0.7291 $\pm$ 0.0086
& 0.7346 $\pm$ 0.0071
& 0.7245 $\pm$ 0.0156
& 0.7363 $\pm$ 0.0102
& \underline{0.7377 $\pm$ 0.0126}
& \textbf{0.7496 $\pm$ 0.0060} \\

\midrule
\multirow{3}{*}{Internal-2}
& IDH
& 0.9161 $\pm$ 0.0206
& \underline{0.9310 $\pm$ 0.0177}
& 0.8009 $\pm$ 0.0148
& 0.8354 $\pm$ 0.0285
& 0.9296 $\pm$ 0.0127
& \textbf{0.9459 $\pm$ 0.0067} \\

& 1p/19q
& 0.8626 $\pm$ 0.0249
& \textbf{0.8764 $\pm$ 0.0248}
& 0.4146 $\pm$ 0.0564
& 0.6426 $\pm$ 0.0808
& 0.8669 $\pm$ 0.0259
& \underline{0.8710 $\pm$ 0.0238} \\

& OS
& 0.7214 $\pm$ 0.0076
& 0.7182 $\pm$ 0.0070
& 0.6874 $\pm$ 0.0118
& 0.6984 $\pm$ 0.0130
& \underline{0.7331 $\pm$ 0.0084}
& \textbf{0.7419 $\pm$ 0.0069} \\

\midrule
\multirow{3}{*}{External-1}
& IDH
& 0.7792 $\pm$ 0.0363
& 0.8279 $\pm$ 0.0310
& 0.5452 $\pm$ 0.0681
& 0.5810 $\pm$ 0.0300
& \underline{0.8321 $\pm$ 0.0282}
& \textbf{0.8587 $\pm$ 0.0274} \\

& 1p/19q
& 0.6968 $\pm$ 0.0512
& 0.7149 $\pm$ 0.0640
& 0.7532 $\pm$ 0.0502
& \underline{0.7567 $\pm$ 0.0907}
& 0.7328 $\pm$ 0.0425
& \textbf{0.7858 $\pm$ 0.0324} \\

& OS
& 0.6247 $\pm$ 0.0172
& 0.6308 $\pm$ 0.0130
& 0.6539 $\pm$ 0.0094
& \underline{0.6635 $\pm$ 0.0156}
& 0.6545 $\pm$ 0.0196
& \textbf{0.6731 $\pm$ 0.0102} \\

\midrule
\multirow{3}{*}{TCGA}
& IDH
& 0.8586 $\pm$ 0.0573
& 0.8957 $\pm$ 0.0255
& 0.8595 $\pm$ 0.0425
& 0.8772 $\pm$ 0.0313
& \underline{0.8999 $\pm$ 0.0179}
& \textbf{0.9240 $\pm$ 0.0126} \\

& 1p/19q
& 0.6987 $\pm$ 0.0565
& 0.7554 $\pm$ 0.0341
& 0.6158 $\pm$ 0.0439
& 0.6239 $\pm$ 0.0597
& \underline{0.7833 $\pm$ 0.0214}
& \textbf{0.8292 $\pm$ 0.0341} \\

& OS
& 0.6801 $\pm$ 0.0146
& 0.6864 $\pm$ 0.0171
& 0.7022 $\pm$ 0.0118
& \textbf{0.7187 $\pm$ 0.0096}
& 0.7082 $\pm$ 0.0155
& \underline{0.7141 $\pm$ 0.0121} \\

\bottomrule
\end{tabular}
}
\end{table}

\section{Discussion and Conclusion}
Combining MRI and histopathology improved mean IDH PR-AUC over either modality alone in all four cohorts under joint training (Table~\ref{tab:ablation}). In External-1, mean IDH PR-AUC was 0.5810 for MRI alone, yet adding MRI to pathology raised it from 0.8279 to 0.8587. MRI was the stronger single modality for 1p/19q and OS in this cohort.

RPG accommodates these differences through task-specific queries. The Slide Adapter enriches patch features with low-magnification tissue context. Each query can then assign different weights to the same patches and MRI regions. Both molecular classifiers also use the OS representation, allowing molecular supervision to shape it during training (Eq.~(\ref{eq:mol-concat})).

The 1p/19q results apply to patients with confirmed IDH mutations. Separate ablations could quantify the contribution of each module. We held TCGA out of downstream training and model selection. Patient overlap remains possible because 3DINO pretraining included TCGA-GBM and TCGA-LGG scans~\cite{3DINO}.

With paired inputs, joint training yielded higher mean scores than single-task training in all 12 comparisons. Fusion showed the most consistent gains for IDH.

\begin{credits}
\subsubsection{\ackname} This work was supported by Brain Science and Brain-like Intelligence Technology - National Science and Technology Major Project 2021ZD0200200. We thank the participants and investigators of The Cancer Genome Atlas (TCGA) Research Network for the data used in this study.

\subsubsection{\discintname}
The authors declare that they have no competing interests.
\end{credits}

\bibliography{main}
\bibliographystyle{splncs04}

\end{document}